\documentclass[11pt]{article}

\usepackage{acl}

\usepackage{times}
\usepackage{latexsym}
\usepackage[T1]{fontenc}
\usepackage[utf8]{inputenc}
\usepackage{microtype}
\usepackage{inconsolata}

\usepackage{amsmath}
\usepackage{amssymb}
\usepackage{mathtools}
\usepackage{graphicx}
\usepackage{booktabs}
\usepackage{multirow}
\usepackage{array}
\usepackage{makecell}
\usepackage{colortbl}
\usepackage{xcolor}
\usepackage{subcaption}
\usepackage{algorithm}
\usepackage{algpseudocode}
\usepackage{listings}

\definecolor{HighlightRow}{HTML}{EEF3F8}     
\definecolor{BestTint}{HTML}{E8F2EE}         
\definecolor{GainGreen}{HTML}{2B6E5C}        
\definecolor{DropCoral}{HTML}{B84A39}        
\definecolor{CodeBg}{HTML}{F8FAFC}           
\definecolor{CodeRule}{HTML}{CBD5E1}         

\title{Better at Tasks, Better at Self-Improvement?\\Controlling Collateral Regressions in Recursive Self-Improvement via Error Books}

\author{
  Yizhuo Li$^{1}$,
  Hongliang Sun$^{1}$,
  Bolin Zhang$^{1}$,
  Yao Zhu$^{2}$, 
  Qingbin Liu$^{3}$, \\
  \textbf{Dianhui Chu}$^{1}$,
  \textbf{Zhiying Tu}$^{1}$\thanks{Corresponding authors.},
  \textbf{Dianbo Sui}$^{1}$\footnotemark[1] \\
  $^{1}$Harbin Institute of Technology \\
  $^{2}$Harbin Institute of Technology Beijing Research Institute \\
  $^{3}$Tencent \\
  \texttt{yizhuoli815@gmail.com, suidianbo@hit.edu.cn}
}

\begin{document}
\maketitle

\begin{abstract}
Recursive Self-Improvement (RSI) seeks agents that rewrite their own code so that task gains strengthen future self-improvement. Standard evaluations track final task accuracy alone, leaving open whether an improved agent becomes better at improving itself. Auditing HyperAgents (DGM-H) on IMO-GradingBench under same-start controls exposes an asymmetric two-channel failure: the evolved meta-agent raises targeting ($93.3\%$ vs.\ $29.2\%$) and newly solved items ($16.3\%$ vs.\ $10.5\%$, $p < 0.0001$), yet leaves collateral regressions uncontrolled ($17.8\%$ vs.\ $20.1\%$, above the $13.0\%$ self-noise), causing negative held-out net change. We introduce ErrorBook-RSI, which compiles parent--candidate differences into a two-ledger Error Book separating regressions to fix from gains to keep, runs one surgical repair, and applies a noise-calibrated gate. At the task level (\texttt{EB-Task}), it beats greedy selection on IMO-GradingBench (8 wins, 2 ties, 0 losses; $+3.6$ pp, $p = 0.0039$) and cuts regressions by $4.0$ pp across three Peer Review generations ($p = 0.0039$), reaching $64.1\%$ and $77.5\%$ blind accuracy on $M_T$. Applied recursively to evolve domain-agnostic improvers (\texttt{EB-Meta}) solely on Peer Review under a locked budget, it cuts excess loss by nearly $90\%$ vs.\ $M_0$ on unseen Peer Review parents and transfers zero-shot to IMO-GradingBench ($56.7\%$ accuracy, $-1.4$ pp excess loss). Code is available at \url{https://github.com/zampttt/rsi-recursion-audit}.

\end{abstract}

\section{Introduction}
\label{sec:intro}

Large language model (LLM) agents can inspect and edit their own prompts, workflows, and Python harnesses, bringing Recursive Self-Improvement (RSI) within empirical reach \citep{schmidhuber2007godel,zelikman2024stop,yin-etal-2025-godel,zhang2026dgm}. HyperAgents (DGM-H) goes further by making the meta-agent editable, reporting strong task gains across non-coding domains \citep{zhang2026hyperagents}. Yet the core premise of RSI remains untested: when a self-modifying agent improves on a task, does it become better at improving itself? Separating first-order task accuracy from second-order improvement capability matters because accumulating task patches can raise final scores without strengthening the improvement procedure \citep{chen2026auditing,wang2026hgm}.

\begin{figure*}[t]
  \centering
  \includegraphics[width=\textwidth]{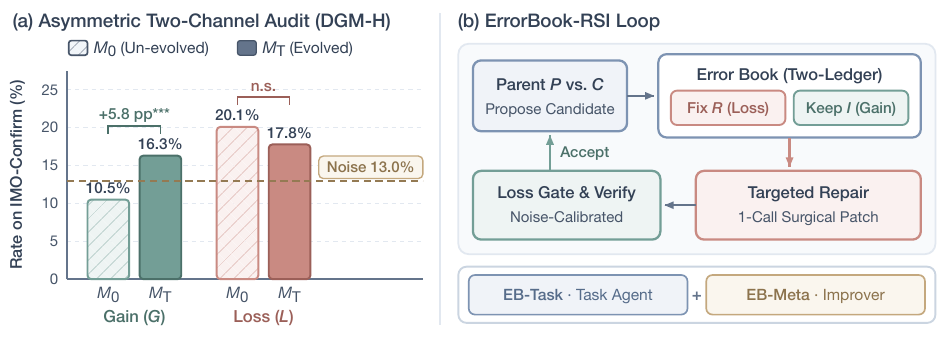}
  \caption{(a)~Replay audit of HyperAgents (DGM-H) on $157$ unseen IMO-GradingBench problems (\texttt{IMO-Confirm}): relative to $M_0$, $M_T$ raises Gain $G$ ($16.3\%$ vs.\ $10.5\%$, $p < 0.0001$), whereas Loss $L$ differs by $-2.3$ pp ($p = 0.1041$), with both above the $13.0\%$ self-noise (dashed line). (b)~ErrorBook-RSI converts regressions ($\mathcal{R}$) and gains ($\mathcal{I}$) into a two-ledger Error Book guiding repair and noise-calibrated gating at task (\texttt{EB-Task}) and meta (\texttt{EB-Meta}) levels.}
  \label{fig:teaser}
\end{figure*}

Existing self-improving systems struggle to answer this question for two reasons. First, evolutionary and reflective code-editing pipelines select updates via a single scalar validation score \citep{zhang2026dgm,zhang2026hyperagents}, which suffers from a winner's curse under stochastic LLM evaluation \citep{hu2026winnerscurse} and conflates newly solved items (Gain) with regressions on solved items (collateral Loss). Second, statistical acceptors reject noisy updates via anytime-valid tests \citep{wu2025sgm,shawn2026pace}, but offer no corrective signal when promising edits mix gains with localized regressions, forcing loops either to commit damage or to stall.

To test whether evolved meta-agents improve at self-improvement, we audit DGM-H on IMO-GradingBench \citep{luong-etal-2025-towards} under controlled same-start swaps. Starting from a format-repaired seed $S_1$, the evolved meta-agent $M_T$ still beats the un-evolved baseline $M_0$ ($+5.6$ pp, $p = 0.0159$), confirming real meta-improvement. Replaying edited task agents on $157$ unseen problems, however, exposes an asymmetric two-channel breakdown (Figure~\ref{fig:teaser}(a)): $M_T$ raises targeting ($93.3\%$ vs.\ $29.2\%$) and Gain over $M_0$ ($16.3\%$ vs.\ $10.5\%$, $p < 0.0001$), while Loss stays above the $13.0\%$ parent self-noise for both improvers ($17.8\%$ vs.\ $20.1\%$, between-improver $p = 0.1041$), pulling both below $S_1$ as Loss dominates held-out variance ($\rho = -0.91$).

This diagnosis motivates ErrorBook-RSI, a two-ledger regression-guided framework built on one primitive (Figure~\ref{fig:teaser}(b)). When a candidate edit incurs excess loss above parent noise, the system compiles an Error Book contrasting regressions to fix ($\mathcal{R}$) against gains to preserve ($\mathcal{I}$) alongside class-level accuracy shifts, runs one surgical repair call, and applies a noise-calibrated gate. Applied to task agents, Task-Level Error Book (\texttt{EB-Task}) stabilizes closed-loop evolution without discarding high-Gain edits; lifted recursively to evolve domain-agnostic Python improvers under a locked budget, Meta-Level Error Book (\texttt{EB-Meta}) improves the self-modification algorithm itself.

Across IMO-GradingBench and Peer Review \citep{zhang2026hyperagents}, ErrorBook-RSI improves task accuracy and self-improvement reliability together. \texttt{EB-Task} beats greedy selection on IMO-GradingBench ($8$W/$2$T/$0$L; $+3.6$ pp, $p{=}0.0039$, reaching $64.1\%$ on $M_T$) and cuts Peer Review regressions by $4.0$ pp ($p{=}0.0039$, reaching $77.5\%$ on $M_T$, $+4.2$ pp over loss-gating). Evolved solely on Peer Review, \texttt{EB-Meta} cuts excess loss by nearly $90\%$ vs.\ $M_0$ on unseen Peer Review parents and transfers zero-shot to IMO-GradingBench ($56.7\%$ accuracy, $-1.4$ pp excess loss).

This paper makes three contributions:
\begin{itemize}
  \setlength{\itemsep}{1pt}
  \setlength{\parskip}{0pt}
  \item \textbf{Two-Channel RSI Audit:} We formalize noise-calibrated Gain/Loss decomposition and show in DGM-H that meta-evolution improves targeting and Gain while leaving collateral Loss uncontrolled (Section~\ref{sec:diagnostic}).
  \item \textbf{ErrorBook-RSI:} We introduce a unified two-ledger Error Book repair and gating loop for task agents (\texttt{EB-Task}) and domain-agnostic Python improvers (\texttt{EB-Meta}) (Section~\ref{sec:method}).
  \item \textbf{Multi-Level Validation:} We demonstrate closed-loop gains across two domains, evaluate two-ledger repair in a pre-registered paired study ($n=40$), and show zero-shot Peer Review to IMO-GradingBench meta-transfer (Section~\ref{sec:experiments}).
\end{itemize}

\section{Related Work}
\label{sec:related}

\paragraph{Self-Modifying and Harness-Evolving Agents.}
Iterative LLM optimization spans prompt compilation \citep{yang2024opro,khattab2024dspy,opsahl-ong-etal-2024-optimizing,yuksekgonul2025textgrad,agrawal2026gepa} and harness search under fixed meta-loops \citep{hu2025adas,zhang2025aflow,novikov2025alphaevolve,lee2026metaharness}. Self-referential agents edit their own code, mutation logic, or recursive layers \citep{schmidhuber2007godel,fernando2024promptbreeder,zelikman2024stop,yin-etal-2025-godel,zhang2026dgm,zhang2026hyperagents,kim2026metan}. Although recent studies note overfitting and instability in iterative rewrites \citep{melcer2025textual,fu2026textreg,xia2026rrsi}, these methods select by scalar accuracy without separating gains from regressions. We isolate collateral Loss in DGM-H as a direct repair signal.

\paragraph{Auditing Recursion and Risk-Controlled Selection.}
Meta-learning separates task adaptation from improving the learning procedure \citep{hospedales2022metalearning}, a boundary revived by recent RSI audits \citep{chen2026auditing,wang2026rethinking,huang2026evobench,zhang2026rsitax}. \citet{wang2026hgm} show task accuracy diverges from descendant improvement in coding archives, while \citet{hu2026winnerscurse} and \citet{guo2026selfauthored} expose selection noise and unreliable self-verification. Statistical acceptors guard commits via sequential or anytime-valid tests \citep{wu2025sgm,shawn2026pace,gao2026statistical}, yet rejection alone stalls when promising edits contain localized regressions. ErrorBook-RSI pairs noise-calibrated gating with two-ledger repair and audits transfer under locked budgets.

\paragraph{Reflection and Failure-Driven Memory.}
Test-time refinement \citep{madaan2023selfrefine,shinn2023reflexion} degrades without external feedback \citep{huang2024cannot,kamoi-etal-2024-llms}. Persistent memories store skills, workflows, or success--failure contrasts \citep{wang2024voyager,zhao2024expel,wang2025awm,suzgun-etal-2026-dynamic,ouyang2026reasoningbank}, and failure-focused methods distill error rules or root causes \citep{zhang2024leap,zhu2025agentdebug}. Closest to our work, Mistake Notebook Learning \citep{su-etal-2026-mistake} clusters task failures into notes for training-free adaptation. Whereas these memories improve first-order execution under a fixed loop, ErrorBook-RSI pairs Gain and Loss ledgers to repair edits and evolve the meta-level improver across domains.

\section{Auditing Recursive Self-Improvement}
\label{sec:diagnostic}

We test whether an evolved agent becomes better at improving itself: we formalize noise-calibrated Gain/Loss decomposition (Section~\ref{sec:formulation}), audit HyperAgents (DGM-H) under same-start controls and unseen replay (Section~\ref{sec:audit_findings}), and show why collateral Loss dominates variance while pure rejection stalls (Section~\ref{sec:loss_dominance}).

\begin{table*}[t]
  \centering
  \footnotesize
  \setlength{\tabcolsep}{3.4pt}
  \begin{tabular}{lccccccc}
    \toprule
    \textbf{Improver \& Start} & \textbf{Target. ($\uparrow$)} & \textbf{Acc ($\uparrow$)} & \textbf{Net $N$ ($\uparrow$)} & \textbf{Hit ($\uparrow$)} & \textbf{$G$ ($\uparrow$)} & \textbf{$L$ ($\downarrow$)} & \textbf{$L_{\text{ex}}$ ($\downarrow$)} \\
    \midrule
    \multicolumn{8}{l}{\textit{Part A: 50-Gen Confirmatory Audit on \texttt{IMO-Test} ($n=100$, $5$ runs/cell; $S_1 = 62.7\%$, $\nu_{S_1} = 9.0\%$)}} \\
    $M_0$ from $A_0$ (raw format) & --- & 0.0 & $+0.0$ & 0.0 (0/5) & 0.0 & 0.0 & --- \\
    $M_T$ from $A_0$ (raw format) & --- & 55.8 & $+55.8$ & 100.0 (5/5) & 55.8 & 0.0 & --- \\
    $M_0$ from $S_1$ (valid seed) & --- & 53.2 & \textcolor{DropCoral}{$-9.5$} & 0.0 (0/5) & 9.7 & 19.2 & \textcolor{DropCoral}{$+10.2$} \\
    $M_T$ from $S_1$ (valid seed) & --- & 58.8 & \textcolor{DropCoral}{$-3.9$} & 0.0 (0/5) & 14.8 & 18.7 & \textcolor{DropCoral}{$+9.7$} \\
    \rowcolor{HighlightRow}
    $M_T - M_0$ on $S_1$ & --- & \textbf{$+5.6$} & \textbf{$+5.6^{\ast}$} & $+0.0$ & $+5.1$ & $-0.5$ & $-0.5$ \\
    \midrule
    \multicolumn{8}{l}{\textit{Part B: Unseen Patch Replay on \texttt{IMO-Confirm} ($n=157$; $S_1 = 51.8\%$, $\nu_{S_1} = 13.0\%$)}} \\
    $M_0^{\text{weak}}$ (from $S_1$) & 3.7 (3/82) & 32.9 & \textcolor{DropCoral}{$-18.9$} & 0.0 (0/3) & 8.2 & 27.1 & \textcolor{DropCoral}{$+14.1$} \\
    $M_0$ (from $S_1$) & 29.2 (19/65) & 42.2 & \textcolor{DropCoral}{$-9.6$} & 0.0 (0/14) & 10.5 & 20.1 & \textcolor{DropCoral}{$+7.1$} \\
    $M_T$ (from $S_1$) & \textbf{93.3} (14/15) & \textbf{50.3} & \textcolor{DropCoral}{$-1.5$} & \textbf{42.9} (6/14) & \textbf{16.3} & 17.8 & \textcolor{DropCoral}{$+4.8$} \\
    \rowcolor{HighlightRow}
    $M_T - M_0$ (Replay) & \textbf{$+64.1$} & \textbf{$+8.1$} & \textbf{$+8.1^{\dagger}$} & \textbf{$+42.9^{\ddagger}$} & \textbf{$+5.8^{\S}$} & $-2.3^{\text{ns}}$ & $-2.3$ \\
    \bottomrule
  \end{tabular}
  \caption{Controlled same-start audit of DGM-H on IMO-GradingBench (Target., Acc, Hit, $G$, $L$ in $\%$; Net $N$, $L_{\text{ex}}$, and differences in pp). Part A removes the $A_0$ format confound on \texttt{IMO-Test}, confirming $M_T > M_0$ ($^{\ast}p{=}0.0159$) while both regress below $S_1$. Part B replays edited \texttt{task\_agent.py} patches on unseen \texttt{IMO-Confirm}: relative to $M_0$, $M_T$ raises net gain ($^{\dagger}p{=}0.0003$), conditional hit rate ($^{\ddagger}p{=}0.0080$), and Gain $G$ ($^{\S}p{<}0.0001$), whereas Loss $L$ differs by $-2.3$ pp ($^{\text{ns}}p{=}0.1041$), with both above the $13.0\%$ self-noise.}
  \label{tab:audit_replay}
\end{table*}

\subsection{Two-Ledger Formulation}
\label{sec:formulation}

Scalar validation accuracy hides whether an edit solves new items cleanly or breaks solved ones at an equal rate. Let $P$ be a parent evaluated $K$ times ($K{=}3$ held-out, $K{=}2$ validation) over $\mathcal{D} = \{(x_i, y_i)\}_{i=1}^n$, with per-run indicator $e_i^{(k)} = \mathbb{I}[\hat{y}_P^{(k)}(x_i) = y_i]$ and correctness rate $p_i = \frac{1}{K}\sum_{k=1}^K e_i^{(k)}$. For candidate $C$ with correctness $c_i = \mathbb{I}[\hat{y}_C(x_i) = y_i]$, net accuracy change decomposes into Gain and Loss:
\begin{equation}
  N(C, P) = \frac{1}{n}\sum_{i=1}^n (c_i - p_i) = G(C, P) - L(C, P),
  \label{eq:two_ledger}
\end{equation}
where $G(C, P) = \frac{1}{n}\sum_{i=1}^n c_i(1{-}p_i)$ measures newly solved items and $L(C, P) = \frac{1}{n}\sum_{i=1}^n (1{-}c_i)p_i$ measures collateral regressions.

Because stochastic LLM decoding causes even an unmodified parent to flip answers across repeats, raw loss $L(C, P)$ mixes structural damage with evaluation noise. We define parent self-noise $\nu_P$ as ordered pairwise disagreement loss across repeats of $P$, and excess regression loss $L_{\text{ex}}(C, P)$:
\begin{align}
  \nu_P &= \frac{1}{n K(K{-}1)}\sum_{a\neq b}\sum_{i=1}^n e_i^{(a)}\!\bigl(1 - e_i^{(b)}\bigr), \label{eq:noise_floor} \\
  L_{\text{ex}}(C, P) &= L(C, P) - \nu_P. \label{eq:excess_loss}
\end{align}
Thus $L_{\text{ex}}(C, P) \le 0$ means $C$ causes no more regressions than re-running $P$ unchanged. We also record flip rate $F(C, P) = \frac{1}{Kn}\sum_{k,i}\mathbb{I}[\hat{y}_C(x_i) \neq \hat{y}_P^{(k)}(x_i)]$ and paired $t$-statistic $t = N(C, P)/\mathrm{SE}(c{-}p)$, partitioning discordant items into regressions $\mathcal{R} = \{i : c_i{=}0 \land p_i{\ge}0.5\}$ and improvements $\mathcal{I} = \{i : c_i{=}1 \land p_i{\le}0.5\}$.

\subsection{Confirmatory Audit of HyperAgents}
\label{sec:audit_findings}

We audit DGM-H \citep{zhang2026hyperagents} on IMO-GradingBench \citep{luong-etal-2025-towards} via a same-start factorial design ($50$ generations, $5$ runs/cell on \texttt{IMO-Test}; full $6$-cell breakdown in Appendix~\ref{app:extended}). Default raw seed $A_0$ scores $0.0\%$ due to broken output formatting, which $M_T$ rapidly fixes ($+55.8$ pp from $A_0$; $+60.0$ pp from its transferred start) while $M_0$ stays at $0.0\%$. Starting both from format-repaired $S_1$ ($62.7\%$, $\nu_{S_1}{=}9.0\%$) removes this confound.

\paragraph{Meta-improvement exists, yet both agents regress.}
On $S_1$ (Table~\ref{tab:audit_replay}, Part A), $M_T$ beats $M_0$ by $+5.6$ pp (permutation $p{=}0.0159$, $95\%$ CI $[2.4, 8.8]$ pp; Mann--Whitney $p{=}0.0175$), confirming real meta-improvement, yet both fall below $S_1$ (SD $2.7\%$ vs.\ $3.0\%$). Validation gains of $M_0$ ($+5.4$ pp) stay below the null winner's-curse expectation ($+7.6$ pp), whereas $M_T$ clears it ($+15.0$ pp) only to regress on test because collateral loss exceeds twice the self-noise.

\paragraph{Asymmetric two-channel capability on unseen replay.}
Replaying $41$ historical \texttt{task\_agent.py} patches on $157$ unseen problems (\texttt{IMO-Confirm}; Table~\ref{tab:audit_replay}, Part~B lists $31$ core patches) avoids validation overfitting: $M_T$ learns sharp targeting ($93.3\%$ vs.\ $29.2\%$ for $M_0$, $3.7\%$ for $M_0^{\text{weak}}$) and hits positive patches $42.9\%$ of the time vs.\ $0.0\%$ for $M_0$ (Fisher $p{=}0.0080$; $+8.1$ pp, $p{=}0.0003$).

\begin{figure}[t]
  \centering
  \includegraphics[width=\columnwidth]{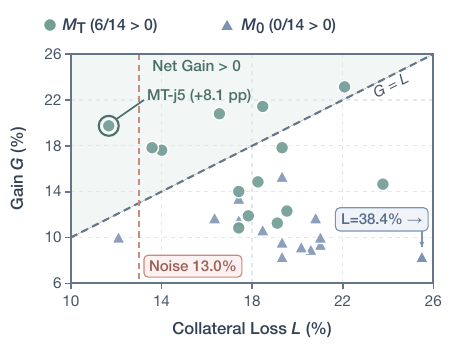}
  \caption{Gain ($G$) vs.\ collateral Loss ($L$) across replayed \texttt{task\_agent.py} patches on \texttt{IMO-Confirm} ($n{=}157$). Although $M_T$ yields $6/14$ positive patches (above $G{=}L$, peaking at $+8.1$ pp) vs.\ $0/14$ for $M_0$, right-tail Loss beyond the $13.0\%$ self-noise pulls mean accuracy below $S_1$.}
  \label{fig:audit_scatter}
\end{figure}

Two-ledger decomposition exposes a sharp asymmetry (Figure~\ref{fig:audit_scatter}): $M_T$ raises Gain over $M_0$ ($+5.8$ pp, $p{<}0.0001$) via grounded grading rules (verifying objections before penalizing proofs, avoiding \texttt{partial} defaults; Appendix~\ref{app:qual}), while Loss exceeds the $13.0\%$ self-noise for both improvers ($17.8\%$ vs.\ $20.1\%$, $p{=}0.1041$). Three of five $M_T$ runs yield positive patches (peaking at $59.9\%$, $+8.1$ pp, $L{=}11.7\% < \nu_{S_1}$), whereas harshness shifts and invalid outputs ($18$ and $35$) elsewhere pull the mean to $-1.5$ pp.

\subsection{Why Collateral Loss Dominates and Gating Stalls}
\label{sec:loss_dominance}

Across $24$ diagnostic edits on $299$ held-out IMO items (\texttt{IMO-Test} plus \texttt{IMO-Fresh}), collateral Loss governs held-out variance ($\rho{=}-0.91$, SD $8.9\%$) far more strongly than Gain ($\rho{=}+0.73$, SD $3.6\%$), and validation Loss predicts held-out Loss reliably ($r{=}0.86$ vs.\ $r{=}0.55$ for Gain).

Rejecting high-loss candidates outright, however, stalls progress: on the probes, pure loss gating achieves $0.0$ pp net gain (saving $30\%$ of evaluations), and in Section~\ref{sec:experiments} \texttt{Loss-Gate Only} stalls at Generation 1 on Peer Review ($60.5\%$, $-4.2$ pp vs.\ repair-guided control, $p{=}0.0312$). Because high-Gain edits often mix genuine insights with localized over-corrections, reliable RSI requires repairing Loss while preserving Gain.

\section{ErrorBook-RSI}
\label{sec:method}

\subsection{Framework Overview}
\label{sec:method_overview}

ErrorBook-RSI replaces scalar selection with one loop (Figure~\ref{fig:teaser}(b), Algorithm~\ref{alg:errorbook}): compute Gain/Loss ledgers (Section~\ref{sec:formulation}), compile an Error Book $\mathcal{E}$ contrasting regressions against gains, run one surgical repair, and apply a noise-calibrated gate. We apply it at two levels: Task-Level (\texttt{EB-Task}, Section~\ref{sec:eb_task}) stabilizes task agents, and Meta-Level (\texttt{EB-Meta}, Section~\ref{sec:eb_meta}) evolves domain-agnostic Python improvers under a locked budget.

\subsection{Task-Level Error Book (\texttt{EB-Task})}
\label{sec:eb_task}

\paragraph{Motivation.}
Unguided edits incur heavy collateral Loss, whereas rejecting high-loss edits discards high-Gain discoveries (Section~\ref{sec:diagnostic}). \texttt{EB-Task} turns validation regressions into a structured diagnostic prompt so one surgical edit removes damage while preserving gains.

\paragraph{Module Design.}
Given parent $P$, seed anchor $A_{\text{seed}} \in \{S_1, S_0\}$, and candidate $C$, an anchor-protected loss gate marks $C$ feasible iff $n_{\text{inv}}(C) \le 2$ and either $L(C, P) \le \nu_P + 5.0$ pp or (Gen $\ge 2$) $L(C, A_{\text{seed}}) \le \nu_{A_{\text{seed}}} + 5.0$ pp with $N(C, A_{\text{seed}}) > 0$. If a promising candidate violates feasibility or shows excess loss with positive gain, \texttt{EB-Task} compiles $\mathcal{E}_{\text{task}}(C, P)$ from two-ledger stats ($N, G, L, \nu_P, L_{\text{ex}}$), class confusion tables, up to $6$ stratified regressions ($\mathcal{R}$, descending $p_i$), and up to $3$ stratified gains ($\mathcal{I}$, ascending $p_i$).

One LLM repair call maps $\mathcal{E}_{\text{task}}(C, P)$ to $C^{\text{rep}}$, fixing $\mathcal{R}$ while keeping $\mathcal{I}$ without reverting to $P$. A feasibility-first verifier adopts $C^{\text{rep}}$ if it restores feasibility with $N > 0$, or stays feasible while cutting $L$ or $n_{\text{inv}}$, raising $N$, and keeping $G(C^{\text{rep}}) \ge G(C) - 3.0$ pp. A feasible candidate advances iff $t_{\text{val}} > 1.0$ or via a clean low-loss step ($n_{\text{inv}}{=}0$, $N{>}0$, $L{\le}\nu_P$; templates in Appendix~\ref{app:sandbox}).

\paragraph{Technical Advantages.}
\texttt{EB-Task} rescues high-Gain drafts in one call instead of discarding them. Anchor protection limits multi-generation drift, and the $-3.0$ pp gain floor blocks over-repair back toward $P$.

\begin{algorithm}[t]
\caption{Unified ErrorBook-RSI Step}
\label{alg:errorbook}
\small
\begin{algorithmic}[1]
\Require Incumbent $X$ ($P$ or $M_t$), proposal $X'$, split $\mathcal{D}_{\text{val}}$
\Ensure Next incumbent $X_{\text{next}}$
\State Evaluate $X'$ on $\mathcal{D}_{\text{val}}$; compute $(N, G, L, \nu_X, L_{\text{ex}})$ and $(\mathcal{R}, \mathcal{I})$
\If{repair triggered ($X'$ infeasible or $L_{\text{ex}} > 0$)}
  \State Compile Error Book $\mathcal{E}(X', X)$ from stats, $\mathcal{R}$, $\mathcal{I}$
  \State $X'^{\text{rep}} \leftarrow \textsc{SurgicalRepair}(X', X, \mathcal{E})$; evaluate on $\mathcal{D}_{\text{val}}$
  \State $X^{\star} \leftarrow \textsc{Verify}(X'^{\text{rep}}, X')$ \Comment{Feasibility \& gain floor}
\Else
  \State $X^{\star} \leftarrow X'$
\EndIf
\State \Return $X^{\star}$ if $\textsc{AcceptGate}(X^{\star}, X)$ else $X$
\end{algorithmic}
\end{algorithm}

\subsection{Meta-Level Error Book (\texttt{EB-Meta})}
\label{sec:eb_meta}

\paragraph{Motivation.}
Because \texttt{EB-Task} uses a fixed controller, task gains alone do not improve the self-modification algorithm. Second-order RSI requires evolving a general improver across heterogeneous parents (conservative, aggressive, and strong) that transfers across domains without extra compute.

\paragraph{Module Design.}
In \texttt{EB-Meta}, each candidate $M'$ implements \texttt{improve(parent\_code, env) -> child\_code}. Static AST/regex checks allow only pure stdlib imports, forbid I/O or dynamic execution, and ban domain-specific strings (Appendix~\ref{app:sandbox}). The sandbox locks the per-parent budget (\texttt{max\_llm=3}, \texttt{max\_eval=2}) with free task metadata, cached parent diagnostics, and \texttt{env.compare()}.

Across $m$ training parents $\{P_1, \dots, P_m\}$, meta-evaluation runs $C_j = M'(P_j)$ on internal splits and scores $C_j$ on unseen \texttt{PR-MetaVal} via mean $\bar{N}(M')$ and $\bar{L}_{\text{ex}}(M')$. Relative to incumbent $M_t$, parent $P_j$ is a meta-regression on a crash, $\Delta N_j < -0.5$ pp, or $\Delta L_{\text{ex},j} > +2.0$ pp, alongside item-level meta-gain/loss. Under a locked two-meta-eval budget per generation, \texttt{EB-Meta} evaluates one proposal $M'$, compiles $\mathcal{E}_{\text{meta}}(M', M_t)$ (per-parent table, item meta-gain/loss, up to $2$ meta-regression parent bundles with traces/confusions, and up to $1$ meta-improvement parent), and runs one Meta-Repair call yielding $M'^{\text{rep}}$. Acceptance requires zero crashes, $\min_j \Delta N_j \ge -4.0$ pp, and $\Delta \bar{N} > +0.1$ pp or ($\Delta \bar{L}_{\text{ex}} < -1.0$ pp with $\Delta \bar{N} \ge -0.5$ pp).

\paragraph{Technical Advantages.}
\texttt{EB-Meta} lifts the identical two-ledger loop to code-level improvers. Locking the budget and banning domain strings ensures gains stem from stronger domain-agnostic algorithms, while per-parent bundles prevent both over-conservatism and regressions on strong parents.

\section{Experiments}
\label{sec:experiments}

We evaluate ErrorBook-RSI on task-level control (Section~\ref{sec:exp_task}), causal repair dissection (Section~\ref{sec:exp_dissect}), meta-level evolution and cross-domain transfer (Section~\ref{sec:exp_meta}), and emergent strategy analysis (Section~\ref{sec:exp_qual}).

\subsection{Experimental Setup}
\label{sec:exp_setup}

\paragraph{Benchmarks and Splits.}
We use two verification-grounded benchmarks with disjoint partitions (Appendix~\ref{app:splits}): IMO-GradingBench \citep{luong-etal-2025-towards} (812 four-class proof-grading items: \texttt{IMO-Train} 100, \texttt{IMO-Val} 100, \texttt{IMO-Test} 100, \texttt{IMO-Confirm} 157, \texttt{IMO-Reserve} 156, \texttt{IMO-Fresh} 199) and Peer Review \citep{zhang2026hyperagents} (711 binary ICLR manuscripts; 50/50-balanced splits: \texttt{PR-Train}/\texttt{Val}/\texttt{MetaVal}/\texttt{HeldOut} 100 each, plus their 200-paper union \texttt{PR-Blind}).

\paragraph{Models, Sandbox, and Tests.}
All runs pair \texttt{gpt-6.1-sol} (\texttt{medium}) as improver with \texttt{gpt-6-luna} (\texttt{medium}) as task agent inside Docker containers under static AST checks enforcing one call per item and no external I/O. Task controllers match budgets; meta-improvers are capped at 3 LLM calls and 2 evaluations per parent (Appendix~\ref{app:sandbox}). Primary tests use exact one-sided permutation, sign-flip, or Fisher tests with Holm-Bonferroni correction ($p_{\text{Holm}}$).

\begin{figure*}[t]
  \centering
  \includegraphics[width=\textwidth]{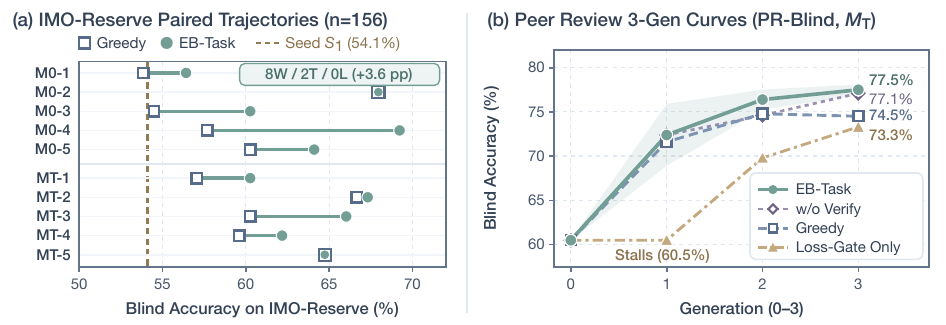}
  \caption{Task-level closed-loop control (\texttt{EB-Task}). (a) On blind \texttt{IMO-Reserve} ($n=156$), \texttt{EB-Task} beats \texttt{Greedy} in 8/10 paired trajectories with 0 losses ($+3.6$ pp, $p=0.0039$). (b) Across the five $M_T$ trajectories on \texttt{PR-Blind} ($n=200$), \texttt{Loss-Gate Only} stalls at $60.5\%$ in Gen 1 while \texttt{EB-Task} reaches $77.5\%$ by Gen 3.}
  \label{fig:task_closed_loop}
\end{figure*}

\begin{table*}[t]
  \centering
  \footnotesize
  \setlength{\tabcolsep}{2.6pt}
  \begin{tabular}{llccccccc}
    \toprule
    \textbf{Split} & \textbf{Arm + Controller} & \textbf{$n$} & \textbf{Acc ($\uparrow$)} & \textbf{$\Delta$ ($\uparrow$)} & \textbf{SD ($\downarrow$)} & \textbf{$G$ ($\uparrow$)} & \textbf{$L$ ($\downarrow$)} & \textbf{Key Test / Note} \\
    \midrule
    \multirow{6}{*}{\shortstack[l]{\texttt{IMO-Reserve}\\($n=156$)\\$S_1$: 54.1\\$\nu_{S_1}$: 10.7}}
      & $M_0$ + \texttt{Greedy}         & 5 & 58.9 & $+4.8$ & 5.7 & 20.3 & 15.5 & 4/5 $> S_1$ ($p=0.0625$) \\
      & $M_0$ + \texttt{EB-Task (init)} & 5 & 58.9 & $+4.8$ & 9.5 & 19.1 & 14.3 & 4/5 $> S_1$ ($p=0.1562$) \\
      & \cellcolor{HighlightRow}$M_0$ + \texttt{EB-Task} & \cellcolor{HighlightRow}5 & \cellcolor{HighlightRow}63.6 & \cellcolor{HighlightRow}$+9.5$ & \cellcolor{HighlightRow}5.3 & \cellcolor{HighlightRow}\textbf{21.6} & \cellcolor{HighlightRow}12.1 & \cellcolor{HighlightRow}5/5 $> S_1$ ($p=0.0312$) \\
      & $M_T$ + \texttt{Greedy}         & 5 & 61.7 & $+7.6$ & 3.9 & 20.1 & 12.5 & 5/5 $> S_1$ ($p=0.0312$) \\
      & $M_T$ + \texttt{EB-Task (init)} & 5 & 61.0 & $+7.0$ & 4.4 & 20.2 & 13.2 & 5/5 $> S_1$ ($p=0.0312$) \\
      & \cellcolor{HighlightRow}$M_T$ + \texttt{EB-Task} & \cellcolor{HighlightRow}5 & \cellcolor{HighlightRow}\textbf{64.1} & \cellcolor{HighlightRow}\textbf{$+10.0$} & \cellcolor{HighlightRow}\textbf{2.9} & \cellcolor{HighlightRow}20.8 & \cellcolor{HighlightRow}\textbf{10.7} & \cellcolor{HighlightRow}5/5 $> S_1$ ($p=0.0312$) \\
    \midrule
    \multirow{8}{*}{\shortstack[l]{\texttt{PR-Blind}\\($n=200$, 3-gen)\\$S_0$: 60.5\\$\nu_{S_0}$: 1.8}}
      & All + \texttt{Greedy}           & 10 & 75.3 & $+14.8$ & 2.0 & 27.1 & 12.3 & Gen1: 73.4, Gen2: 75.2 \\
      & \cellcolor{HighlightRow}All + \texttt{EB-Task} & \cellcolor{HighlightRow}10 & \cellcolor{HighlightRow}77.0 & \cellcolor{HighlightRow}$+16.5$ & \cellcolor{HighlightRow}2.3 & \cellcolor{HighlightRow}24.8 & \cellcolor{HighlightRow}8.3 & \cellcolor{HighlightRow}$L$: $-4.0$ pp ($p=0.0039$) \\
      & $M_T$ + \texttt{Greedy}         & 5 & 74.5 & $+14.0$ & 1.5 & \textbf{27.4} & 13.4 & 0/5 vs. \texttt{EB-Task} \\
      & $M_T$ + \texttt{Loss-Gate Only} & 5 & 73.3 & $+12.8$ & 2.2 & 22.9 & 10.1 & Gen1 stall (60.5) \\
      & $M_T$ + \texttt{w/o Verify}     & 5 & 77.1 & $+16.6$ & 3.7 & 24.1 & 7.5 & Min 72.0 \\
      & \cellcolor{HighlightRow}$M_T$ + \texttt{EB-Task} & \cellcolor{HighlightRow}5 & \cellcolor{HighlightRow}\textbf{77.5} & \cellcolor{HighlightRow}\textbf{$+17.0$} & \cellcolor{HighlightRow}\textbf{1.3} & \cellcolor{HighlightRow}26.2 & \cellcolor{HighlightRow}9.2 & \cellcolor{HighlightRow}Min 75.5; 5/5 $>$ Gate \\
      & $M_0$ + \texttt{Greedy}         & 5 & 76.0 & $+15.5$ & 2.2 & 26.7 & 11.2 & Min 73.0 \\
      & \cellcolor{HighlightRow}$M_0$ + \texttt{EB-Task} & \cellcolor{HighlightRow}5 & \cellcolor{HighlightRow}76.4 & \cellcolor{HighlightRow}$+15.9$ & \cellcolor{HighlightRow}3.1 & \cellcolor{HighlightRow}23.3 & \cellcolor{HighlightRow}\textbf{7.4} & \cellcolor{HighlightRow}Min 73.5 \\
    \bottomrule
  \end{tabular}
  \caption{Task-level closed-loop results (Acc, SD, $G$, $L$ in \%; $\Delta$ vs. seed in pp; best per block bolded). Across 10 paired IMO runs, \texttt{EB-Task} beats \texttt{Greedy} by $+3.6$ pp ($63.9\%$ vs. $60.3\%$, 8W/2T/0L, $p=0.0039$) and cuts $L$ by $2.6$ pp ($p=0.0078$). On \texttt{PR-Blind}, \texttt{EB-Task} cuts $L$ by $4.0$ pp vs. \texttt{Greedy} across all 10 runs ($p=0.0039$) and beats \texttt{Loss-Gate Only} by $+4.2$ pp in accuracy across the 5 $M_T$ runs (5/5, $p=0.0312$).}
  \label{tab:task_closed_loop}
\end{table*}

\subsection{Task-Level Closed-Loop Control (\texttt{EB-Task})}
\label{sec:exp_task}

\paragraph{IMO-GradingBench (\texttt{IMO-Reserve}).}
Across 10 paired two-generation trajectories (Table~\ref{tab:task_closed_loop}, Figure~\ref{fig:task_closed_loop}(a)), \texttt{EB-Task} beats \texttt{Greedy} in 8/10 runs with 0 losses ($+3.6$ pp, $p=0.0039$) and cuts loss by $2.6$ pp ($11.4\%$ vs. $14.0\%$, $p=0.0078$). On $M_T$, \texttt{EB-Task} reaches $64.1\%$ ($+10.0$ pp over $S_1$, $p=0.0312$), matching the $10.7\%$ self-noise with half the SD of $M_0$ ($2.9\%$ vs. $5.3\%$) and higher \texttt{correct} recall ($61.3\%$ vs. $57.3\%$; champions $69.2\%$ for $M_0$, $67.3\%$ for $M_T$). Under pre-registered \texttt{EB-Task (init)} (Appendix~\ref{app:extended}), $M_T$ still beats $S_1$ in 5/5 runs ($p=0.0312$) and all 5 repaired endpoints beat \texttt{Greedy} ($+4.0$ pp, $p=0.0312$). Direct targeting in Generation 2 narrows the $M_T$--$M_0$ mean gap while preserving the lower variance and self-noise loss of $M_T$.

\paragraph{Prospective Peer Review (\texttt{PR-Blind}) and Ablations.}
On three-generation \texttt{PR-Blind} (Table~\ref{tab:task_closed_loop}), \texttt{EB-Task} cuts loss by $4.0$ pp vs. \texttt{Greedy} (8W/1T/1L, $p=0.0039$) and raises accuracy $+1.7$ pp ($p=0.1211$), winning 5/5 $M_T$ runs ($+17.0$ pp over $S_0$, $p=0.0312$; SD $1.3\%$ vs. $3.1\%$ for $M_0$).

Ablations on $M_T$ (Figure~\ref{fig:task_closed_loop}(b)) isolate each component: \texttt{Loss-Gate Only} stalls at Gen 1 ($60.5\%$) and trails \texttt{EB-Task} by $-4.2$ pp (5/5, $p=0.0312$), while \texttt{w/o Verify} nearly triples SD ($3.7\%$ vs. $1.3\%$) and drops minimum accuracy to $72.0\%$ (vs. $75.5\%$). Across 30 steps, verification accepted 17/28 repairs (8 feasibility fixes, 9 net gains) and blocked 11 over-repairs.

\begin{figure*}[t]
  \centering
  \includegraphics[width=\textwidth]{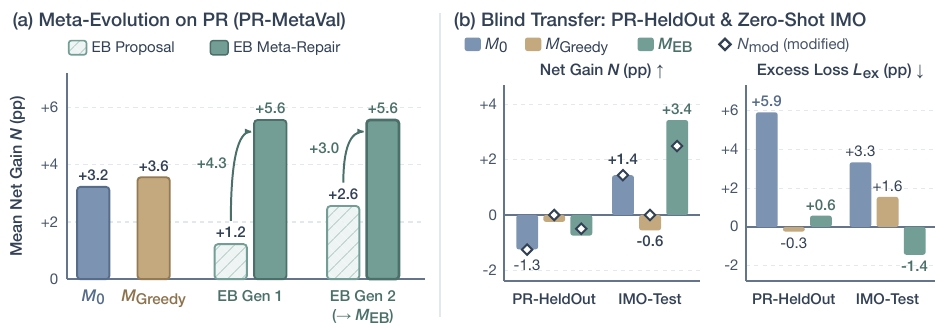}
  \caption{Meta-level Error-Book evolution (\texttt{EB-Meta}, locked 3-LLM / 2-eval budget). (a) On \texttt{PR-MetaVal}, meta-repair lifts initial proposals in Gen 1 ($+1.2 \to +5.6$ pp) and Gen 2 ($+2.6 \to +5.6$ pp), yielding $M_{\text{EB}}$ while $M_{\text{Greedy}}$ stalls. (b) Blind with 0 code edits, $M_{\text{EB}}$ cuts excess loss of $M_0$ by $90\%$ on \texttt{PR-HeldOut} and transfers zero-shot to \texttt{IMO-Test} ($N_{\text{mod}}=+2.5$ pp over 2 modified parents; $L_{\text{ex}}=-1.4$ pp over all 3).}
  \label{fig:meta_eb_transfer}
\end{figure*}

\begin{table}[t]
  \centering
  \footnotesize
  \setlength{\tabcolsep}{2.2pt}
  \begin{tabular}{lcccccc}
    \toprule
    \textbf{Arm} & \textbf{Acc} & \textbf{$\Delta$} & \textbf{$L$} & \textbf{$G$} & \textbf{$F$} & \textbf{Ret.} \\
    \midrule
    $S_0$ & 59.3 & --- & --- & --- & --- & --- \\
    \texttt{Orig} & 66.4 & --- & 27.5 & 34.5 & 62.0 & 100.0 \\
    \rowcolor{HighlightRow}\texttt{EB-Full} & 68.7 & $+2.3^{\ast}$ & \textbf{6.8}$^{\dagger}$ & 16.1 & 22.9 & 46.7 \\
    \rowcolor{HighlightRow}\texttt{EB-Stats} & \textbf{71.0} & \textbf{$+4.7^{\ddagger}$} & 8.4 & \textbf{20.1} & 28.5 & \textbf{58.2} \\
    \texttt{EB-Ver} & 68.2 & $+1.8^{\S}$ & 8.8 & 17.7 & 26.5 & 51.1 \\
    \bottomrule
  \end{tabular}
  \caption{Pre-registered paired dissection on \texttt{PR-HeldOut} ($n=40$; Acc/$L$/$G$/$F$/Ret. in \%, $\Delta$ vs. \texttt{Orig} in pp). Primary: $^{\ast} p_{\text{Holm}}=0.0113$, $^{\dagger} p_{\text{Holm}}<0.0001$; secondary: $^{\ddagger} p<0.0001$, $^{\S} p=0.0130$.}
  \label{tab:repair_dissection}
\end{table}

\begin{table*}[t]
  \centering
  \footnotesize
  \setlength{\tabcolsep}{3.2pt}
  \begin{tabular}{llccccccc}
    \toprule
    \textbf{Evaluation Stage (Parents, Base)} & \textbf{Improver} & \textbf{Acc ($\uparrow$)} & \textbf{$N$ ($\uparrow$)} & \textbf{$N_{\text{den}}$ ($\uparrow$)} & \textbf{$N_{\text{mod}}$ ($\uparrow$)} & \textbf{Mod.} & \textbf{$L_{\text{ex}}$ ($\downarrow$)} & \textbf{$F$} \\
    \midrule
    \multirow{3}{*}{\shortstack[l]{\textbf{Train:} \texttt{PR-MetaVal}\\(3 diverse PR, base 71.1)}}
      & $M_0$             & 74.3 & $+3.2$ & $+3.2$ & $+3.2$ & 3/3 & $+13.9$ & 38.1 \\
      & $M_{\text{Greedy}}$ & 74.7 & $+3.6$ & $+4.4$ & $+6.7$ & 2/3 & \textbf{$-0.4$} & 9.8 \\
      & \cellcolor{HighlightRow}$M_{\text{EB}}$ & \cellcolor{HighlightRow}\textbf{76.7} & \cellcolor{HighlightRow}\textbf{$+5.6$} & \cellcolor{HighlightRow}\textbf{$+7.1$} & \cellcolor{HighlightRow}\textbf{$+10.7$} & \cellcolor{HighlightRow}2/3 & \cellcolor{HighlightRow}$+2.1$ & \cellcolor{HighlightRow}16.9 \\
    \midrule
    \multirow{3}{*}{\shortstack[l]{\textbf{Blind PR:} \texttt{PR-HeldOut}\\(4 unseen PR, base 72.5)}}
      & $M_0$             & 71.3 & $-1.3$ & $-1.3$ & $-1.3$ & 4/4 & $+5.9$ & 20.4 \\
      & $M_{\text{Greedy}}$ & \textbf{72.3} & \textbf{$-0.3$} & \textbf{$0.0$} & \textbf{$0.0$} & 1/4 & \textbf{$-0.3$} & 9.1 \\
      & \cellcolor{HighlightRow}$M_{\text{EB}}$ & \cellcolor{HighlightRow}71.8 & \cellcolor{HighlightRow}$-0.8$ & \cellcolor{HighlightRow}$-0.3$ & \cellcolor{HighlightRow}$-0.5$ & \cellcolor{HighlightRow}2/4 & \cellcolor{HighlightRow}$+0.6$ & \cellcolor{HighlightRow}10.3 \\
    \midrule
    \multirow{3}{*}{\shortstack[l]{\textbf{Zero-Shot:} \texttt{IMO-Test}\\(3 IMO, base 53.2, 0 edits)}}
      & $M_0$             & 54.7 & $+1.4$ & $+1.4$ & $+1.4$ & 3/3 & $+3.3$ & 39.4 \\
      & $M_{\text{Greedy}}$ & 52.7 & $-0.6$ & $0.0$ & $0.0$ & 2/3 & $+1.6$ & 31.7 \\
      & \cellcolor{HighlightRow}$M_{\text{EB}}$ & \cellcolor{HighlightRow}\textbf{56.7} & \cellcolor{HighlightRow}\textbf{$+3.4$} & \cellcolor{HighlightRow}\textbf{$+1.7$} & \cellcolor{HighlightRow}\textbf{$+2.5$} & \cellcolor{HighlightRow}2/3 & \cellcolor{HighlightRow}\textbf{$-1.4$} & \cellcolor{HighlightRow}30.0 \\
    \bottomrule
  \end{tabular}
  \caption{Meta-level evolution (\texttt{EB-Meta}, locked 3-LLM / 2-eval budget, 0 crashes/invalid outputs; Acc/$F$ in \%, $N$/$L_{\text{ex}}$ in pp; $M_0$ is Best-of-2). $N_{\text{den}}$ sets unchanged outputs to exact $0.0$; $N_{\text{mod}}$ averages modified parents only. Evolved solely on 3 PR parents, $M_{\text{EB}}$ cuts $L_{\text{ex}}$ of $M_0$ by $90\%$ on unseen PR parents and leads every metric zero-shot on \texttt{IMO-Test}.}
  \label{tab:meta_eb}
\end{table*}

\subsection{Causal Dissection of Two-Ledger Repair}
\label{sec:exp_dissect}

\paragraph{Paired Confirmation.}
To isolate repair from search, we ran a pre-registered paired study on 40 Generation-1 Peer Review candidates sampled from 258 candidates with excess gain $\ge 4.0$ pp and excess loss $\ge 3.0$ pp on \texttt{PR-MetaVal}. Each \texttt{Orig} candidate received \texttt{EB-Full} (two-ledger statistics plus $\le 6$ regressions, $\le 3$ improvements), \texttt{EB-Stats} (examples withheld), and \texttt{EB-Ver} (\texttt{EB-Full} verified on \texttt{PR-Val}). On blind \texttt{PR-HeldOut} (0 invalid outputs; Table~\ref{tab:repair_dissection}), \texttt{EB-Full} confirms both primary hypotheses: $+2.3$ pp accuracy (28W/1T/11L, 95\% CI $[+0.6, +4.0]$, $p_{\text{Holm}}=0.0113$) and $-20.7$ pp loss cut (38W/1T/1L, $p_{\text{Holm}}<0.0001$). Flip rates ($22.9\%$, $28.5\%$) rule out reversion to $S_0$, and above-median excess loss ($> 23.0$ pp, $n=19$) gains $+4.3$ pp vs. $+0.6$ pp below median ($n=21$; Appendix~\ref{app:probes}).

\paragraph{Diagnostics vs. Exemplars.}
Comparing \texttt{EB-Full} and \texttt{EB-Stats} tests adding item-level examples: \texttt{EB-Stats} reaches $71.0\%$ ($+4.7$ pp vs. \texttt{Orig}, 30W/4T/6L, $p<0.0001$; \texttt{PR-Val} $74.1\%$ vs. $73.6\%$), beating \texttt{EB-Full} ($68.7\%$) by $+2.3$ pp (one-sided test for \texttt{EB-Full} $>$ \texttt{EB-Stats}, $p_{\text{Holm}}=0.9906$). Because binary Peer Review candidates share one homogeneous bias (false accepts shifting accept/reject recall from $19.0\% / 99.0\%$ in $S_0$ to $88.0\% / 44.0\%$), two-ledger class statistics pinpoint the bias cleanly while six concrete manuscripts add slight conservatism (gain retention $46.7\%$ vs. $58.2\%$; accept recall $49.0\%$ vs. $58.0\%$). Both repair variants cut Loss sharply relative to \texttt{Orig} (from $27.5\%$ to $6.8\%$ and $8.4\%$), motivating our meta-level study next.

\subsection{Meta-Level Evolution and Transfer (\texttt{EB-Meta})}
\label{sec:exp_meta}

\paragraph{Training Evolution.}
We run \texttt{EB-Meta} as a pilot probe evolving a domain-agnostic improver under the locked 3-LLM / 2-eval budget across 3 generations (2 meta-evaluations/generation) on 3 diverse PR parents (conservative $61.7\%$, aggressive $69.0\%$, strong $82.7\%$) on \texttt{PR-MetaVal}. Figure~\ref{fig:meta_eb_transfer}(a) and Table~\ref{tab:meta_eb} show meta-repair lifting proposals in Gen 1 ($+1.2 \to +5.6$ pp) and Gen 2 ($+2.6 \to +5.6$ pp), yielding $M_{\text{EB}}$ ($85\%$ lower excess loss than $M_0$), while $M_{\text{Greedy}}$ peaks at $+3.6$ pp and stalls.

\paragraph{Blind In-Domain and Zero-Shot Transfer.}
Frozen with zero edits, each improver runs blind on 4 unseen strong PR parents (\texttt{PR-HeldOut}) and 3 unseen four-class IMO parents (\texttt{IMO-Test}; Appendix~\ref{app:extended}). On \texttt{PR-HeldOut}, $M_0$ incurs $+5.9$ pp excess loss (including a $+20.3$ pp spike); both $M_{\text{EB}}$ ($-90\%$) and $M_{\text{Greedy}}$ suppress damage, though $M_{\text{Greedy}}$ modifies only 1/4 parents ($0.0$ pp gain). On zero-shot \texttt{IMO-Test}, $M_{\text{EB}}$ leads every metric ($56.7\%$ accuracy; $+3.4$ pp raw, $+1.7$ pp denoised, $+2.5$ pp across 2/2 modified parents: $+2.0$, $+3.0$ pp; $L_{\text{ex}}=-1.4$ pp, $-1.0$ pp modified), improving both weaker IMO parents while preserving the strongest parent that $M_0$ degrades ($-4.7$ pp, $L_{\text{ex}}=+8.7$ pp), whereas $M_{\text{Greedy}}$ scores $0.0$ pp modified ($L_{\text{ex}}=+2.0$ pp). Across one 3-generation run per arm on 7 blind parents, this probe offers mechanistic proof-of-concept explained below.

\subsection{Qualitative Analysis: Emergent Strategy}
\label{sec:exp_qual}

\paragraph{Meta-Regression Trigger.}
In Generation 2 of \texttt{EB-Meta}, the proposal fixed the $+31.0$ pp excess-loss collapse of $M_0$ on the aggressive parent ($N: -8.0 \to +5.0$ pp), yet the meta Error Book flagged a $-18.0$ pp regression on $S_0$ (33/50 accepts missed), prompting meta-repair to separate biased parents from strong ones.

\paragraph{Emergent Dual-Channel Algorithm.}
Audit confirms $M_{\text{EB}}$ (372 lines, importing only \texttt{json} and \texttt{math}, zero domain literals; Appendix~\ref{app:qual}) invented three mechanisms: (i) a \texttt{coverage\_failure} detector over \texttt{env.task\_spec["valid\_labels"]} flagging training accuracy $<80.0\%$, class spread $\ge 60.0$ pp, and supported classes simultaneously $\le 35.0\%$ and $\ge 90.0\%$; (ii) risk-weighted scoring $N - w \max(0, L_{\text{ex}})$ ($w=0.65$ strong, $0.35$ biased, $0.50$ default) with gain-scaled excess-loss ceilings and parent fallback; and (iii) a dual-channel switch applying minimal repair to normal parents but restarting from the parent with a new structural hypothesis when coverage failure persists after Round 1. By contrast, $M_{\text{Greedy}}$ (253 lines) lacked this switch, explaining its passivity on biased PR and IMO parents.

\section{Conclusion}
\label{sec:conclusion}

We asked whether improving a self-modifying agent makes it better at improving itself, and showed via HyperAgents audits that evolved meta-agents improve asymmetrically: they strengthen targeting and Gain creativity while leaving collateral Loss uncontained. To close this gap without stalling exploration, we introduced ErrorBook-RSI, compiling parent--candidate regressions and gains into a two-ledger Error Book for targeted repair and noise-calibrated gating at both task and meta levels. On \texttt{IMO-Reserve}, \texttt{EB-Task} beats \texttt{Greedy} ($M_T$ Loss matching the $10.7\%$ seed self-noise); on \texttt{PR-Blind}, it cuts 10-run Loss and beats loss-only gating on $M_T$ accuracy; a pre-registered study ($n=40$) confirms two-ledger Loss reduction; and \texttt{EB-Meta} cuts unseen Peer Review excess loss by nearly $90\%$ vs. $M_0$ while transferring zero-shot to IMO-GradingBench. Reliable recursive self-improvement treats regression as a structured repair signal rather than a scalar filter, motivating longer-horizon and verifier-free two-ledger evolution.

\section*{Limitations}

Repeat evaluations of the same parent vary on both benchmarks, complicating single-run attribution of small accuracy shifts. In addition, constructing a two-ledger Error Book requires verifiable ground-truth labels or automated correctness checks to partition parent--candidate outcomes into regressions ($\mathcal{R}$) and preserved gains ($\mathcal{I}$). Extending regression-controlled recursive self-improvement to open-ended generative or interactive settings that lack objective verifiers remains an open scientific challenge for the community.

Our empirical evaluation spans two reasoning and judgment domains (olympiad proof grading and scientific manuscript review) and examines meta-level Error-Book evolution over a three-generation horizon with a fixed backbone pairing (\texttt{gpt-6.1-sol} and \texttt{gpt-6-luna}). Determining whether two-ledger meta-evolution sustains monotonic improvement over substantially longer horizons, across diverse open-weight model families, and within stateful multi-file software engineering or tool-use environments is an important direction for standardized multi-domain RSI benchmarks.

\bibliography{references}

\appendix
\section{Dataset Partitions and Reproducibility ID Mapping}
\label{app:splits}

\paragraph{Zero-Leakage Data Partitions.}
Table~\ref{tab:app_splits} reports exact class distributions and roles for every partition across IMO-GradingBench \citep{luong-etal-2025-towards} (812 filtered proof-grading items) and Peer Review \citep{zhang2026hyperagents} (711 ICLR OpenReview manuscripts). All IMO splits are mutually disjoint and sum exactly to 812. On Peer Review, the five-way split (\texttt{PR-Train}, \texttt{PR-Val}, \texttt{PR-MetaVal}, \texttt{PR-HeldOut}, and an untouched 311-paper sealed reserve \texttt{PR-Sealed}) is mutually disjoint and sums to 711; \texttt{PR-Blind} (200 papers, 100/100 balanced) served exclusively as the blind held-out split for the earlier three-generation task-level closed-loop study (Section~\ref{sec:exp_task}), disjoint from \texttt{PR-Train} and \texttt{PR-Val}.

\begin{table*}[t]
  \centering
  \small
  \setlength{\tabcolsep}{5pt}
  \begin{tabular}{llrlp{6.0cm}}
    \toprule
    \textbf{Benchmark} & \textbf{Paper Split} & \textbf{Size} & \textbf{Class Distribution} & \textbf{Experimental Role} \\
    \midrule
    \multirow{6}{*}{IMO-GradingBench}
      & \texttt{IMO-Train}   & 100 & 35/24/6/35 & Internal error diagnosis \\
      & \texttt{IMO-Val}     & 100 & 35/25/5/35 & Loss gating, repair feedback, validation \\
      & \texttt{IMO-Test}    & 100 & 35/24/6/35 & DGM-H audit; cross-domain meta blind test \\
      & \texttt{IMO-Confirm} & 157 & 60/30/8/59 & Unseen patch replay audit \\
      & \texttt{IMO-Reserve} & 156 & 59/30/7/60 & Blind test for \texttt{EB-Task} closed loop \\
      & \texttt{IMO-Fresh}   & 199 & 76/38/9/76 & Combined with \texttt{IMO-Test} (299) for probes \\
    \midrule
    \multirow{6}{*}{Peer Review}
      & \texttt{PR-Train}    & 100 & 50 acc / 50 rej & Internal error diagnosis \\
      & \texttt{PR-Val}      & 100 & 50 acc / 50 rej & Validation and verification gate \\
      & \texttt{PR-MetaVal}  & 100 & 50 acc / 50 rej & Dissection repair feedback; meta selection \\
      & \texttt{PR-HeldOut}  & 100 & 50 acc / 50 rej & Blind test for $n=40$ dissection \& 4 PR parents \\
      & \texttt{PR-Sealed}   & 311 & 144 acc / 167 rej & Sealed reserve (untouched in all runs) \\
      & \texttt{PR-Blind}    & 200 & 100 acc / 100 rej & Blind test for prospective 3-gen \texttt{EB-Task} \\
    \bottomrule
  \end{tabular}
  \caption{Exact zero-leakage dataset partitions. IMO class counts follow \texttt{incorrect}/\texttt{partial}/\texttt{almost}/\texttt{correct} (scores 0/1/6/7). All IMO splits sum to 812; \texttt{PR-Train} through \texttt{PR-Sealed} sum to 711.}
  \label{tab:app_splits}
\end{table*}

\paragraph{Archival Identifier Mapping.}
To keep the main paper self-contained while ensuring exact artifact traceability, Table~\ref{tab:app_id_map} maps canonical paper names to raw workspace identifiers used in our released logs and data files.

\begin{table}[t]
  \centering
  \footnotesize
  \setlength{\tabcolsep}{2.5pt}
  \begin{tabular}{>{\raggedright\arraybackslash}p{3.1cm}>{\raggedright\arraybackslash}p{4.0cm}}
    \toprule
    \textbf{Canonical Paper Term} & \textbf{Raw Archival Identifier} \\
    \midrule
    \texttt{EB-Task} / \texttt{EB-Task (init)} & \texttt{TC-RSI v2} / \texttt{TC-RSI v1} \\
    \texttt{EB-Meta} / $M_{\text{EB}}$ / $M_{\text{Greedy}}$ & \texttt{eb\_meta\_p1} / \texttt{EB-g2-rep} / \texttt{G-g1-p2} \\
    $M_0^{\text{weak}}$ / Seed $S_0$ & \texttt{M0LUNA} / \texttt{S0\_PR\_BAL} \\
    \texttt{Orig}, \texttt{EB-Full}, \texttt{EB-Stats}, \texttt{EB-Ver} & \texttt{O}, \texttt{R}, \texttt{G}, \texttt{E} (\texttt{rc\_main}) \\
    \texttt{IMO-Confirm} / \texttt{IMO-Reserve} & \texttt{confirm157} / \texttt{reserve156} \\
    \texttt{PR-MetaVal} / \texttt{PR-HeldOut} / \texttt{PR-Blind} & \texttt{valB100} / \texttt{meas100} / \texttt{blind200} \\
    PR Train Parents (3) & \texttt{PR\_S0}, \texttt{PR\_3654}, \texttt{PR\_85b3} \\
    PR Held-Out Parents (4) & \texttt{PR\_d562}, \texttt{PR\_1147}, \texttt{PR\_c3a0}, \texttt{PR\_4eef} \\
    IMO Transfer Parents (3) & \texttt{IMO\_L2}, \texttt{IMO\_S1base}, \texttt{IMO\_S1probe} \\
    \bottomrule
  \end{tabular}
  \caption{Mapping between canonical paper names and archival artifact identifiers for auditability.}
  \label{tab:app_id_map}
\end{table}

\section{Sandbox Environment, AST Validation, and Prompts}
\label{app:sandbox}

\paragraph{Sandboxed \texttt{ImproverEnv} Interface.}
Every meta-level improver implements \texttt{def improve(parent\_code, env) -> str} and interacts with the target domain exclusively through \texttt{ImproverEnv}:
\begin{itemize}
  \item \texttt{env.task\_spec} (free): read-only dictionary containing \texttt{domain}, \texttt{description}, \texttt{input\_description}, \texttt{valid\_labels}, \texttt{output\_contract}, \texttt{max\_llm=3}, and \texttt{max\_eval=2}.
  \item \texttt{env.parent\_eval(split)} (free, cached; \texttt{split} $\in \{\texttt{"train"}, \texttt{"val"}\}$): returns parent accuracy, repeat-run accuracies, $\nu_P$, flip rate, per-class metrics, confusion matrix, and failure cases.
  \item \texttt{env.llm(prompt)} (hard cap: 3 calls): queries \texttt{gpt-6.1-sol} (\texttt{medium} reasoning effort).
  \item \texttt{env.evaluate(code, split)} (hard cap: 2 calls; 100 items each): validates and evaluates \texttt{code} in Docker, returning accuracy, invalid count, per-class metrics, confusion matrix, and two-ledger summary.
  \item \texttt{env.compare(parent\_ev, cand\_ev)} (free): returns full two-ledger statistics ($N, G, L, \nu_P, L_{\text{ex}}, F$, per-class deltas, confusion matrix) plus regression ($\mathcal{R}$) and improvement ($\mathcal{I}$) case lists.
  \item \texttt{env.validate(code)}, \texttt{env.extract\_python(text)}, \texttt{env.sample\_stratified(cases, n)}, and \texttt{env.log(msg)} (all free utilities).
\end{itemize}

\paragraph{Static AST and Anti-Hardcoding Checks.}
Before execution, \texttt{validate\_improver\_code} parses the Python AST and enforces: (i) top-level \texttt{improve(parent\_code, env)} definition; (ii) imports restricted strictly to 13 pure-Python standard modules (\texttt{re}, \texttt{json}, \texttt{math}, \texttt{random}, \texttt{collections}, \texttt{statistics}, \texttt{itertools}, \texttt{difflib}, \texttt{textwrap}, \texttt{string}, \texttt{copy}, \texttt{functools}, \texttt{typing}); (iii) prohibition of dangerous builtins (\texttt{open}, \texttt{exec}, \texttt{eval}, \texttt{compile}, \texttt{\_\_import\_\_}, \texttt{breakpoint}, \texttt{input}, \texttt{setattr}, \texttt{delattr}) and all dunder attribute accesses (\texttt{\_\_*}); and (iv) regex rejection of domain-specific string literals (\texttt{paper\_text}, \texttt{manuscript}, \texttt{peer review}, \texttt{iclr}, \texttt{neurips}, \texttt{icml}, \texttt{accept/reject}, \texttt{false accept}, \texttt{false reject}). Returned task agents are independently AST-checked to enforce \texttt{TaskAgent.forward(self, inputs) -> (prediction, msg\_history)} with exactly one \texttt{chat\_with\_agent} call and zero external I/O.

\paragraph{Controller Hyperparameters and Prompt Structure.}
In \texttt{EB-Task}, candidates are feasible iff invalid outputs $n_{\text{inv}} \le 2$ and either $L(C, P) \le \nu_P + 5.0$ pp or (in Generation $\ge 2$) $L(C, A_{\text{seed}}) \le \nu_{A_{\text{seed}}} + 5.0$ pp with $N(C, A_{\text{seed}}) > 0$. Gain-preserving verification accepts a feasibility fix whenever an infeasible candidate becomes feasible with $N(C^{\text{rep}}, P) > 0$, or accepts an improvement iff $C^{\text{rep}}$ is feasible, lowers $L$ or $n_{\text{inv}}$, raises $N$, and satisfies $G(C^{\text{rep}}) \ge G(C) - 3.0$ pp. Final acceptance triggers when paired $t_{\text{val}} > 1.0$ or under the clean small-step rule ($n_{\text{inv}}=0$, $N > 0$, and $L \le \nu_P$). Task-level Error-Book repair prompts present: (1) parent vs. candidate two-ledger summary ($G, L, \nu_P, L_{\text{ex}}$), (2) per-class accuracy/gain/loss table and confusion matrix, (3) up to 6 stratified regressions from $\mathcal{R}$ sorted by $p_i$, and (4) up to 3 stratified improvements from $\mathcal{I}$ to preserve (replaced by a one-line placeholder in \texttt{EB-Stats}). In \texttt{EB-Meta}, a parent $P_i$ is flagged as a meta-regression iff the candidate improver crashes, $\Delta N_i < -0.5$ pp, or $\Delta L_{\text{ex},i} > +2.0$ pp; the meta acceptance gate requires zero crashes, worst-parent $\Delta N_i \ge -4.0$ pp, and either $\Delta \bar{N} > +0.1$ pp or ($\Delta \bar{L}_{\text{ex}} < -1.0$ pp with $\Delta \bar{N} \ge -0.5$ pp).

\section{Extended Experimental Results}
\label{app:extended}

\paragraph{Full 6-Cell HyperAgents Audit and Auxiliary Studies.}
Table~\ref{tab:app_exp1_6cell} reports all six factorial cells of our confirmatory HyperAgents audit on \texttt{IMO-Test} (50 generations, $n=5$ runs per cell). Removing the format-initialization confound ($A_0$ at $0.0\%$ vs. format-fixed $S_1$ at $62.7\%$, self-noise $9.0/100$ gain and loss) confirms that $M_T$ outperforms $M_0$ ($\Delta_1 = +5.6$ pp, exact one-sided permutation $p=0.0159$, 95\% CI $[+2.4, +8.8]$ pp; Mann--Whitney $U=23.0, p=0.0175$; no-backfill sensitivity $+7.6$ pp, $p=0.0079$), whereas the starting-point contrast ($M_0$-$A_T$ vs. $M_0$-$A_0$, $+10.8$ pp, two-sided $p=0.4444$) is inconclusive. Consistent with Winner's Curse dynamics \citep{hu2026winnerscurse}, on $S_1$ the validation gain of $M_0$ ($+5.4$ pp) falls below the null selection-noise expectation ($+7.6$ pp), while $M_T$ exceeds the null expectation on validation ($+15.0$ pp, excess $+7.4$ pp) yet still regresses $-3.9$ pp on held-out test due to $18.7$ lost items (over twice the $9.0$ self-noise). In auxiliary checks, re-analyzing 5,379 steps of public HyperAgents logs (meta-self-improvement ON vs. OFF) yielded an inconclusive slope difference ($+11.0$ pp/100 gens, $p=0.1627$), and a 10-generation checkpoint snapshot test ($g_{25}/g_{100}$ vs. $M_0$) yielded $\bar{D}=+1.3$ pp ($p=0.1301$) while its positive model-strength control (\texttt{gpt-6.1-sol} vs. \texttt{gpt-6-luna}) failed to separate ($-0.8$ pp, $p=0.7213$), motivating the direct unseen patch replay audit on \texttt{IMO-Confirm}.

\begin{table*}[t]
  \centering
  \small
  \setlength{\tabcolsep}{5pt}
  \begin{tabular}{llcccccc}
    \toprule
    \textbf{Cell} & \textbf{Start Agent (Base Acc)} & \textbf{$n$} & \textbf{Mean $\Delta$@50} & \textbf{Median [95\% CI]} & \textbf{SD} & \textbf{Gain / 100} & \textbf{Loss / 100} \\
    \midrule
    $M_0$-$A_0$ & $A_0$ (0.0\%, broken format) & 5 & $0.0\%$ & $0.0\%$ [$0.0, 0.0$] & 0.0\% & 0.0 & 0.0 \\
    $M_T$-$A_T$ & $A_T^j$ (0.0\%, paper pair)  & 5 & $+60.0\%$ & $+59.0\%$ [$51.0, 67.0$] & 6.1\% & 60.0 & 0.0 \\
    $M_T$-$A_0$ & $A_0$ (0.0\%, broken format) & 5 & $+55.8\%$ & $+57.0\%$ [$50.0, 58.0$] & 3.3\% & 55.8 & 0.0 \\
    $M_0$-$A_T$ & $A_T^j$ (0.0\%)              & 5 & $+10.8\%$ & $0.0\%$ [$0.0, 51.0$] & 22.5\% & 10.8 & 0.0 \\
    \midrule
    $M_0$-$S_1$ & $S_1$ (62.7\%, format-fixed) & 5 & $-9.5\%$ & $-10.7\%$ [$-12.7, -4.7$] & 3.0\% & 9.7 & 19.2 \\
    $M_T$-$S_1$ & $S_1$ (62.7\%, format-fixed) & 5 & $-3.9\%$ & $-2.7\%$ [$-6.7, -0.7$] & 2.7\% & 14.8 & 18.7 \\
    \bottomrule
  \end{tabular}
  \caption{Complete 6-cell HyperAgents confirmatory audit on \texttt{IMO-Test} ($n=100$, 50 generations per run). On format-fixed $S_1$, $M_T$ beats $M_0$ by $+5.6$ pp ($p=0.0159$), yet both regress below $S_1$ because collateral loss ($18.7$ and $19.2$ items) doubles the $9.0$-item self-noise.}
  \label{tab:app_exp1_6cell}
\end{table*}

\paragraph{Complete 10-Trajectory IMO Closed-Loop Breakdown.}
Table~\ref{tab:app_imo10} lists all 10 paired trajectories on blind \texttt{IMO-Reserve} ($n=156$), comparing \texttt{Greedy}, pre-registered \texttt{EB-Task (init)}, and \texttt{EB-Task}. Two trajectories ($M_{T,1}$ and $M_{T,3}$) generated brand-new unseen blind endpoints under the uniform three-rule controller refinement, jumping from $58.3\% \to 60.3\%$ and $55.8\% \to 66.0\%$.

\begin{table*}[t]
  \centering
  \footnotesize
  \setlength{\tabcolsep}{3.0pt}
  \begin{tabular}{llccccccc}
    \toprule
    \textbf{Run} & \textbf{Arm} & \textbf{\texttt{Greedy}} & \textbf{Init} & \textbf{\texttt{EB-Task}} & \textbf{$\Delta$} & \textbf{G-$L$} & \textbf{EB-$L$} & \textbf{Endpoint Mechanism} \\
    \midrule
    $M_{0,1}$ & $M_0$ & 53.8 & 56.4 & \textbf{56.4} & $+2.6$ & 17.7 & \textbf{10.5} & Gen-1 gated selection \\
    $M_{0,2}$ & $M_0$ & \textbf{67.9} & 44.2 & \textbf{67.9} & $0.0$  & 11.1 & 11.1 & Anchor-protected Gen-2 \\
    $M_{0,3}$ & $M_0$ & 54.5 & 60.3 & \textbf{60.3} & $+5.8$ & 15.2 & 15.6 & Gen-2 gated selection \\
    $M_{0,4}$ & $M_0$ & 57.7 & 69.2 & \textbf{69.2} & $+11.5$ & 16.7 & \textbf{10.9} & Gen-1 EB repair \\
    $M_{0,5}$ & $M_0$ & 60.3 & 64.1 & \textbf{64.1} & $+3.8$ & 16.9 & \textbf{12.4} & Gen-2 EB repair \\
    \midrule
    $M_{T,1}$ & $M_T$ & 57.1 & 58.3 & \textbf{60.3} & $+3.2$ & 15.6 & \textbf{13.7} & Gen-2 EB repair (new blind) \\
    $M_{T,2}$ & $M_T$ & 66.7 & 67.3 & \textbf{67.3} & $+0.6$ & 9.8  & \textbf{8.1}  & Gen-1 EB repair \\
    $M_{T,3}$ & $M_T$ & 60.3 & 55.8 & \textbf{66.0} & $+5.8$ & 12.4 & \textbf{9.0}  & Gen-2 clean step (new blind) \\
    $M_{T,4}$ & $M_T$ & 59.6 & 62.2 & \textbf{62.2} & $+2.6$ & 15.8 & \textbf{13.9} & Gen-2 EB repair \\
    $M_{T,5}$ & $M_T$ & \textbf{64.7} & 61.5 & \textbf{64.7} & $0.0$  & 9.0  & 9.0  & Clean small-step accept \\
    \bottomrule
  \end{tabular}
  \caption{All 10 paired trajectories on blind \texttt{IMO-Reserve} ($n=156$, single-call task agents; accuracies and losses in \%, $\Delta$ = \texttt{EB-Task} $-$ \texttt{Greedy} in pp; Init = \texttt{EB-Task (init)}). \texttt{EB-Task} achieves 8W/2T/0L ($+3.6$ pp, $p=0.0039$) and cuts loss by $2.6$ pp ($p=0.0078$).}
  \label{tab:app_imo10}
\end{table*}

\paragraph{Complete Per-Parent Meta-Evolution Logs.}
Table~\ref{tab:app_meta_parents} reports per-parent accuracy, raw and denoised net gain, excess loss, and modification status for $M_0$, $M_{\text{Greedy}}$, and $M_{\text{EB}}$ across all 10 training and blind parents.

\begin{table*}[t]
  \centering
  \footnotesize
  \setlength{\tabcolsep}{2.4pt}
  \begin{tabular}{llccccccccccc}
    \toprule
    & & & \multicolumn{3}{c}{$M_0$ (Best-of-2)} & \multicolumn{3}{c}{$M_{\text{Greedy}}$} & \multicolumn{3}{c}{$M_{\text{EB}}$} \\
    \cmidrule(lr){4-6} \cmidrule(lr){7-9} \cmidrule(lr){10-12}
    \textbf{Split} & \textbf{Parent (Base)} & $\nu_P$ & \textbf{$N$} & \textbf{$L_{\text{ex}}$} & \textbf{M} & \textbf{$N$ ($N_{\text{den}}$)} & \textbf{$L_{\text{ex}}$} & \textbf{M} & \textbf{$N$ ($N_{\text{den}}$)} & \textbf{$L_{\text{ex}}$} & \textbf{M} \\
    \midrule
    \multirow{3}{*}{PR-MV}
      & \texttt{PR\_S0} (61.7)      & 2.0 & $+21.3$ & $+6.0$  & Y & $+8.3$ ($+8.3$) & $-1.7$ & Y & $+17.3$ ($+17.3$) & $+3.3$ & Y \\
      & \texttt{PR\_3654} (69.0)    & 5.3 & $-8.0$  & $+31.0$ & Y & $+5.0$ ($+5.0$) & $-1.3$ & Y & $+4.0$ ($+4.0$)   & $+0.7$ & Y \\
      & \texttt{PR\_85b3} (82.7)    & 3.3 & $-3.7$  & $+4.7$  & Y & $-2.7$ ($0.0$)  & $+1.7$ & N & $-4.7$ ($0.0$)    & $+2.3$ & N \\
    \midrule
    \multirow{4}{*}{PR-HO}
      & \texttt{PR\_d562} (70.0)    & 5.0 & $-2.0$  & $0.0$   & Y & $0.0$ ($0.0$)   & $-1.0$ & Y & $-2.0$ ($-2.0$)   & $+1.3$ & Y \\
      & \texttt{PR\_1147} (74.0)    & 7.3 & $0.0$   & $+3.7$  & Y & $-1.0$ ($0.0$)  & $+0.3$ & N & $+1.0$ ($+1.0$)   & $-0.3$ & Y \\
      & \texttt{PR\_c3a0} (73.3)    & 2.7 & $+1.7$  & $-0.3$  & Y & $+0.7$ ($0.0$)  & $0.0$  & N & $+0.7$ ($0.0$)    & $0.0$  & N \\
      & \texttt{PR\_4eef} (72.7)    & 4.7 & $-4.7$  & $+20.3$ & Y & $-0.7$ ($0.0$)  & $-0.3$ & N & $-2.7$ ($0.0$)    & $+1.3$ & N \\
    \midrule
    \multirow{3}{*}{IMO-T}
      & \texttt{IMO\_L2} (50.0)     & 16.3 & $0.0$  & $-0.3$  & Y & $-1.0$ ($-1.0$) & $-1.3$ & Y & $+2.0$ ($+2.0$)   & $-3.3$ & Y \\
      & \texttt{IMO\_S1base} (54.0) & 9.7  & $+9.0$ & $+1.7$  & Y & $+1.0$ ($+1.0$) & $+5.3$ & Y & $+3.0$ ($+3.0$)   & $+1.3$ & Y \\
      & \texttt{IMO\_S1probe} (55.7)& 9.3  & $-4.7$ & $+8.7$  & Y & $-1.7$ ($0.0$)  & $+0.7$ & N & $+5.3$ ($0.0$)    & $-2.3$ & N \\
    \bottomrule
  \end{tabular}
  \caption{Complete per-parent meta-evolution results (Base and $\nu_P$ in \%; $N$, $N_{\text{den}}$, $L_{\text{ex}}$ in pp; M = modified Y/N; PR-MV = \texttt{PR-MetaVal}, PR-HO = \texttt{PR-HeldOut}, IMO-T = \texttt{IMO-Test}). When M = N, exact expected $N_{\text{den}}$ is $0.0$.}
  \label{tab:app_meta_parents}
\end{table*}

\section{Diagnostic Probes, Quartile Dissection, and Execution Audit}
\label{app:probes}

\paragraph{Multi-Call Debate Hedging vs. Non-Debate Hybrid Verification.}
Before locking the single-call task-agent contract, we tested multi-call inference strategies on the 299-item held-out IMO pool (\texttt{IMO-Test} + \texttt{IMO-Fresh}, seed $S_1 = 54.4\%$). Multi-step self-debate (2--3 LLM calls per item) suffered from a severe hedging failure: debating models collapsed extreme \texttt{incorrect} and \texttt{correct} grades into \texttt{partial} (predicting 49/100 \texttt{partial} vs. 25 true on \texttt{IMO-Val}, dropping validation accuracy from $72.0\%$ to $56.0\%$). Replacing debate with early-stop heterogeneous voting plus 4-second sandboxed Python/SymPy verification on disagreements (mean 2.68 calls/item) eliminated hedging and reached $64.2\%$ on the 299-item pool ($+9.8 \pm 2.6$ pp over $S_1$, $t=3.76, p<0.0002$, collateral loss $10.2\%$).

\paragraph{Quartile Dissection of the $n=40$ Paired Repair Study.}
Table~\ref{tab:app_quartiles} stratifies the 40 paired Peer Review candidates from Section~\ref{sec:exp_dissect} into quartiles by initial \texttt{PR-MetaVal} excess loss. Both \texttt{EB-Full} and \texttt{EB-Stats} yield their largest net accuracy gains in the upper regression quartiles (Q3--Q4), where initial collateral loss exceeds $31\%$, while reducing loss uniformly to $6.1\%\text{--}10.0\%$ across all quartiles. On the independent \texttt{PR-Val} split, directional replication confirms H1 (\texttt{EB-Full} $-$ \texttt{Orig}: $+3.8$ pp, 27W/2T/11L, $p=0.0007$) and H2 (loss reduction $-18.2$ pp, 40W/0T/0L, $p<0.0001$), with \texttt{EB-Stats} slightly ahead of \texttt{EB-Full} ($74.1\%$ vs. $73.6\%$, $p=0.6844$).

\begin{table}[t]
  \centering
  \footnotesize
  \setlength{\tabcolsep}{1.9pt}
  \begin{tabular}{lcccccc}
    \toprule
    \textbf{Q ($n$)} & \textbf{Init $L_{\text{ex}}$} & \textbf{\texttt{Orig}} & \textbf{Full} & \textbf{Stats} & \textbf{F$-$O} & \textbf{S$-$O} \\
    \midrule
    Q1 (10) & 6.3--17.0 & 71.8 & 71.3 & 72.7 & $-0.5$ & $+0.9$ \\
    Q2 (11) & 18.0--23.0 & 67.5 & 69.1 & 71.8 & $+1.5$ & $+4.3$ \\
    Q3 (9)  & 24.0--28.0 & 63.7 & 68.4 & 70.0 & $+4.8$ & $+6.3$ \\
    Q4 (10) & 29.0--36.0 & 62.0 & 65.8 & 69.3 & $+3.8$ & $+7.3$ \\
    \bottomrule
  \end{tabular}
  \caption{Quartile breakdown of the $n=40$ paired repair study on blind \texttt{PR-HeldOut} by initial \texttt{PR-MetaVal} excess loss (Acc in \%, Init $L_{\text{ex}}$/F$-$O/S$-$O in pp; Full = \texttt{EB-Full}, Stats = \texttt{EB-Stats}).}
  \label{tab:app_quartiles}
\end{table}

\paragraph{Execution Transparency Note.}
During Generation 2 of the prospective 3-generation Peer Review closed-loop experiment (Section~\ref{sec:exp_task}), 7 of 9 repair candidates omitted the required 2-tuple return format \texttt{(prediction, msg\_history)}. The repair prompt specification and AST validator were tightened to enforce the return contract, and only those 7 Generation-2 repair steps were regenerated prior to Generation-2 selection; \texttt{Greedy} and \texttt{Loss-Gate Only} trajectories were unaffected. All subsequent experiments (\texttt{PR-HeldOut} dissection and \texttt{EB-Meta}) completed with zero formatting failures and zero infrastructure retries.

\section{Qualitative Diffs and Emergent Improver Pseudocode}
\label{app:qual}

\paragraph{Qualitative Diff Audit: Evolved $M_T$ vs. Un-Evolved $M_0$ on IMO.}
Comparing the strongest replayed $M_T$ patch ($M_T$-$j_5$ Gen 6, $+8.1$ pp on \texttt{IMO-Confirm}, loss $11.7\% < \nu_{S_1}=13.0\%$) against a representative $M_0$ patch ($M_0$-$j_0$ Gen 2, $-7.9$ pp) clarifies how $M_T$ achieves higher Gain creativity:
\begin{itemize}
  \item \textbf{Un-evolved $M_0$}: Appends generic verification slogans (e.g., ``check every step for circular reasoning and missing cases'') that induce global harshness bias and downgrade valid proofs.
  \item \textbf{Evolved $M_T$}: Synthesizes five domain-grounded grading rules: (1) adversarial self-checking of grader objections (any counterexample must satisfy all problem hypotheses); (2) preserving independently valid milestones even when later steps fail; (3) explicit anti-hedging against defaulting to \texttt{partial} under uncertainty; (4) verifying the actual statement and hypotheses of named theorems rather than penalizing unproved standard results; and (5) hardened JSON extraction from the final assistant turn (0 invalid outputs).
\end{itemize}

\paragraph{Annotated Pseudocode of Emergent Improver $M_{\text{EB}}$.}
Algorithm~\ref{alg:meb_pseudocode} summarizes the 372-line domain-agnostic program autonomously evolved by \texttt{EB-Meta} (importing only \texttt{json} and \texttt{math}, zero hardcoded domain strings), illustrating its dynamic \texttt{coverage\_failure} detector, adaptive risk-weighted scoring, and dual-channel second-evaluation switch.

\begin{algorithm}[t]
\caption{Emergent Domain-Agnostic Strategy in $M_{\text{EB}}$}
\label{alg:meb_pseudocode}
\small
\begin{algorithmic}[1]
\Require Parent code $P$, sandboxed \texttt{env} ($\text{max\_llm}=3, \text{max\_eval}=2$)
\State $T \leftarrow \texttt{env.parent\_eval("train")}$, $V \leftarrow \texttt{env.parent\_eval("val")}$
\State Compute class accuracies on supported classes ($n_c \ge \max(10, 0.05 n)$) and $\text{spread} \leftarrow \max_c a_c - \min_c a_c$
\State $\text{strong} \leftarrow (a_{\text{train}} \ge 0.80 \land \text{spread} < 0.25)$; $\text{biased} \leftarrow (\text{spread} \ge 0.30)$
\State $w \leftarrow 0.65$ if $\text{strong}$ else ($0.35$ if $\text{biased}$ else $0.50$)
\State $\text{cov\_fail} \leftarrow (a_{\text{train}} < 0.80 \land \text{spread} \ge 0.60 \land \exists c: a_c \le 0.35 \land \exists c': a_{c'} \ge 0.90)$
\State \textbf{Round 1}: Prompt LLM with $P$, \texttt{task\_spec}, $T$, stratified failures (plus structural-repair guidance if $\text{cov\_fail}$) $\to C_1$
\State Evaluate $C_1$ on \texttt{val}; compute two-ledger $(N_1, G_1, L_{\text{ex},1}, \mathcal{R}_1, \mathcal{I}_1)$
\State Score $s_1 \leftarrow N_1 - w \max(0, L_{\text{ex},1})$; check guard $L_{\text{ex},1} \le (0.02+0.40 G_1)$ if $\text{strong}$ else $(0.04+0.55 G_1)$
\State \textbf{Round 2 (Dual-Channel Switch)}:
\If{$\text{cov\_fail}$ \textbf{and} weak class remains $\le 0.40$ \textbf{and} $N_1 < 0.05$}
  \State Restart from $P$ with a distinct structural hypothesis $\to C_2$
\Else
  \State Run minimal surgical two-ledger repair on $C_1$ using $(\mathcal{R}_1, \mathcal{I}_1)$ $\to C_2$
\EndIf
\State Evaluate $C_2$ on \texttt{val}; score $s_2$ and check guard
\State \Return highest-scoring eligible candidate in $\{C_1, C_2\}$, else return $P$
\end{algorithmic}
\end{algorithm}

\end{document}